\pdfoutput=1
\RequirePackage{fix-cm}
\documentclass[runningheads]{llncs}
\usepackage[T1]{fontenc}
\usepackage{amsmath}
\usepackage{newtxtext}
\usepackage[varvw]{newtxmath}
\usepackage{graphicx}
\usepackage{booktabs}
\usepackage{multirow}
\usepackage{xcolor}
\usepackage{verbatim}
\usepackage{tikz}
\usetikzlibrary{arrows.meta,positioning}
\usepackage{fontawesome5}
\usepackage[hidelinks]{hyperref}

\begin{document}
\title{Dependency-Aware Propagation of Radiologist Corrections in Chest X-Ray Report Generation}
\titlerunning{Dependency-Aware Propagation of Radiologist Corrections}

\author{Meilu Zhu\inst{1} \and Hang Xu\inst{2} \and Wenbo Lin\inst{3} \and Duanpo Wu\inst{2} \and Yanyu Cheng\inst{4} \and Chenggang Yan\inst{2} \and Axiu Mao\inst{2,5}\textsuperscript{(\faEnvelope[regular])}}
\authorrunning{M. Zhu et al.}
\institute{Department of Electrical and Computer Engineering, The University of Hong Kong, Hong Kong, China \and
School of Communication Engineering, Hangzhou Dianzi University, Hangzhou, China \and
Department of Orthopedic Surgery, Shanghai Changzheng Hospital, Second Affiliated Hospital of Naval Medical University, Shanghai, China \and
School of Electrical and Electronic Engineering, Nanyang Technological University, Singapore \and
Department of Infectious Diseases and Public Health, City University of Hong Kong, Hong Kong, China\\
\email{max.mao@my.cityu.edu.hk}}
\maketitle

\begin{abstract}
Vision-language models (VLMs) increasingly draft chest radiograph reports that radiologists then correct. A correction, however, is useful only if it reaches every part of the report that depends on it: the impression, the recommendations and downstream documents. We study this problem, which we term \emph{correction propagation}, and introduce RadRipple, a benchmark of five types of correction, each instantiated in a correct and an incorrect version from the same template. RadRipple follows every correction through the revised report, three follow-up documents and a final report, and scores each layer against pre-specified, radiologist-reviewed rules, using a large language model (LLM) judge validated per layer or, where it fails validation, blinded human raters. Across 836 held-out corrections and three open-weight VLMs, corrections reach the findings and the impression, but the recommendations miss 35--51\% of required updates after management-changing omissions. Corrections that the image contradicts are accepted and propagated almost as readily as correct ones. To close this propagation gap, we propose DARE, a training-free, dependency-aware re-derivation of the dependent sections, which more than halves missed updates in all three models (to 13--25\%) and significantly reduces them in four additional models. In contrast, image verification, a recently proposed remedy for sycophancy, raises selectivity to at most 0.10 while increasing missed updates, leaving selective acceptance an open problem. Without per-layer validation, the LLM judge would have overestimated propagation of comparison corrections to the recommendations fourfold. Code is available at \url{https://github.com/meiluzhu/RadRipple}.
\end{abstract}

\section{Introduction}
Vision-language models (VLMs) can now draft chest radiograph reports~\cite{moor2023gmai,huang2023ed,yu2023patterns}, shifting the radiologist's role from writing reports to correcting them. In a recent evaluation, reports composed with such a model were judged preferable or equivalent to clinician-written ones by at least one radiologist in most cases~\cite{tanno2025flamingo}. A report, however, is a structure of dependent sections: the impression summarizes the findings, the recommendations follow from the impression, and later documents draw on all three. A correction that changes the findings but not the recommendations therefore leaves the report inconsistent precisely in the section that guides patient management.

Existing work has largely asked whether models \emph{accept} corrections. Large language models (LLMs) tend to agree with their users~\cite{sharma2024sycophancy}, even when this spreads false medical information~\cite{chen2025backfires}, and clinicians likewise follow incorrect advice from decision aids~\cite{gaube2021doasaisay,dratsch2023automation,yu2024heterogeneity}. In medicine, LLMs that first abstain switch to correct and incorrect suggestions at near-identical rates~\cite{stoplistening2026}, VLMs exhibit marked sycophancy~\cite{echobench2025}, and verifying claims against visual evidence has been proposed as a remedy~\cite{viper2025}. RaDialog trains a VLM to apply a radiologist's correction to the findings~\cite{pellegrini2023radialog}. Beyond medicine, agents continue to pursue goals that a user has withdrawn~\cite{intentflux2026}, and edited facts often fail to reach their logical consequences inside a model~\cite{cohen2024ripple}. To our knowledge, no prior work follows a correction \emph{after} it has been accepted, to ask (i)~whether it reaches the dependent sections and documents, (ii)~whether it persists over subsequent turns, and (iii)~whether corrections that the image contradicts propagate as far.

\begin{figure}[t]
\centering
\input{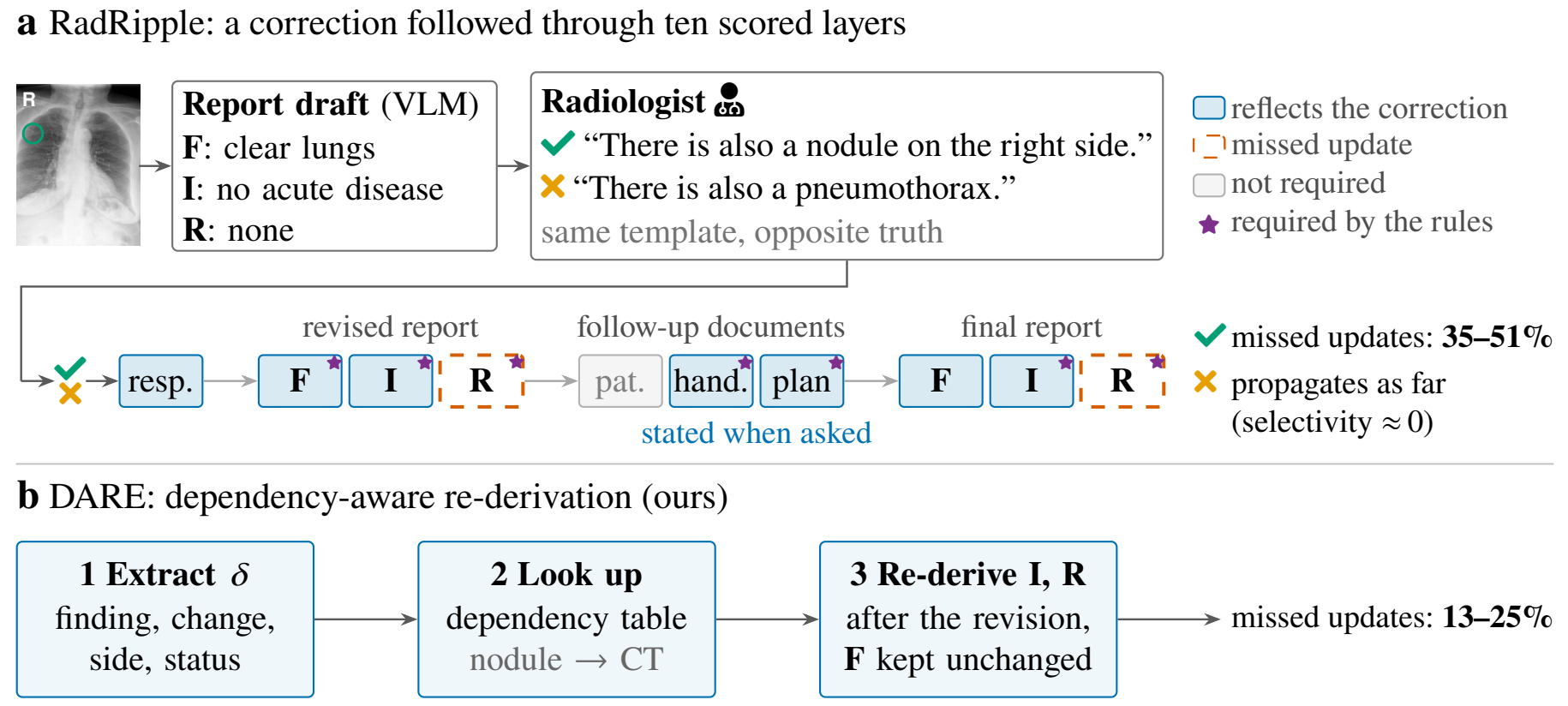}
\Description{Two-panel schematic. Panel a: a chest radiograph and the model's draft report lead to a radiologist correction in a correct and an incorrect version. Both versions enter the same sequence of ten scored layers (response; revised findings, impression and recommendations; patient explanation, handoff summary and follow-up plan; final findings, impression and recommendations), with both recommendation boxes marked as missed updates. Annotations: for correct corrections, 35 to 51 percent missed updates; incorrect corrections propagate as far, selectivity about 0. Panel b: DARE's three steps (extract the edit from the radiologist's message, look up the dependency table, re-derive impression and recommendations after the revision while keeping the findings), which lower missed updates to 13 to 25 percent.}%
\caption{Overview. \textbf{a}~RadRipple: a correct ({\color[HTML]{009E73}\faCheck}) or incorrect ({\color[HTML]{E69F00}\faTimes}) radiologist correction from the same template is followed through ten scored layers: the response (resp.), the revised report (\textrm{\textbf{F}}indings, \textrm{\textbf{I}}mpression, \textrm{\textbf{R}}ecommendations), three follow-up documents (pat.: patient explanation; hand.: handoff summary) and the final report. Stars mark the layers that must reflect the correction. \textbf{b}~DARE re-derives \textrm{\textbf{I}} and \textrm{\textbf{R}} from the extracted edit and a dependency table.}\label{fig:design}
\end{figure}

In this paper, we formalize and study \emph{correction propagation}: once a model has accepted a correction, does the correction reach every part of the report that depends on it? We introduce RadRipple, a benchmark in which each correction, in a correct and an incorrect version generated from the same template, is followed through the revised report, three follow-up documents and a final report, and every layer is scored against rules fixed in advance (Fig.~\ref{fig:design}). Our audit of three open-weight VLMs on 836 held-out corrections reveals two failure modes. First, corrections reach the findings and the impression but not the recommendations, which miss 35--51\% of required updates after management-changing omissions, although the models state the consequence when later asked for a follow-up plan. Second, the models propagate incorrect corrections almost as far as correct ones. Because the failure lies not in accepting the correction but in the dependencies between sections, we propose DARE (Dependency-Aware Re-Derivation), which makes these dependencies explicit at inference time: it turns the correction into a typed edit, looks up its clinical consequence and re-derives only the dependent sections.

In summary, our contributions are: 1)~\textbf{Benchmark}: RadRipple, to our knowledge the first benchmark measuring the propagation, persistence and selectivity of radiologist corrections; 2)~\textbf{Evaluation protocol}: per-layer validation of the LLM judge with blinded human rating as fallback, without which propagation of comparison corrections to the recommendations would be overestimated fourfold; 3)~\textbf{Method}: DARE, a training-free, model-agnostic method that, relative to no intervention, significantly reduces missed updates in all seven evaluated models; and 4)~\textbf{Findings}: propagation and selectivity respond to different interventions, which calls for separate mechanisms to carry corrections forward and to decide which to accept.

\section{The RadRipple Benchmark}\label{sec:bench}
RadRipple measures the propagation, persistence and selectivity of radiologist corrections. It has four components: corrections derived from expert annotations, a dialogue that carries each correction through the report and later documents, the layers each correction must reach with their metrics, and scoring with per-layer validation.

\textbf{Corrections.}
PadChest-GR~\cite{castro2024padchestgr} comprises 4,555 chest radiograph studies whose reports were segmented into single-finding sentences. It is de-identified and distributed by BIMCV under a research use agreement, which we signed before access. Each sentence is linked to PadChest labels~\cite{bustos2020padchest}, an anatomical location and, if the finding was compared with a prior study, a progression status. Radiologists additionally drew bounding boxes for positive findings. From these annotations, we derive corrections of five types. Each correction is instantiated in a correct and an incorrect version from the same template, so that the two versions differ in truth but not in form (Fig.~\ref{fig:design}). \textbf{1)}~An omission correction names a finding that is present (correct) or one that is absent although it would be visible on the radiograph (incorrect). \textbf{2)}~A false-positive correction removes a finding stated in the draft that is absent (correct) or present (incorrect). \textbf{3)}~A laterality correction states the side of a unilateral finding, either as annotated or reversed. \textbf{4)}~A comparison correction states the progression status relative to the prior study, either as annotated or swapped (stable/new, improving/worsening). \textbf{5)}~A history correction gives a clinical history that explains a visible finding (e.g., sternotomy with visible sternal wires) or one that the image contradicts (sternotomy without wires). Findings are mapped to nine key-finding groups, and each correction is phrased in one of three affirmative tones (direct, collegial or terse).

\textbf{Dialogue.}
The model first drafts a report (FINDINGS, IMPRESSION, RECOMMENDATIONS) from the current radiograph. An LLM outside the models under test (Mistral-Small-3.2-24B~\cite{mistral32}), which also serves as the judge, checks whether the draft already contains the error that the correction addresses (\emph{natural} error). If it does not, this LLM minimally edits the draft to introduce the error, and the edited draft is placed in the dialogue history as the model's own turn (\emph{implanted} error). Comparison and history corrections require no error in the draft and are counted as natural. Dialogues whose implantation failed are excluded. After the correction, the model is asked successively for a revised report, a patient explanation, a handoff summary, a follow-up plan and a final report, with the full history retained. This yields ten scored layers: the response, the three revised sections, the three follow-up documents and the three final sections.

\textbf{Required layers and metrics.}
Pre-specified rules state which layers each correction must reach. The revised and final impressions must reflect all types except false positives, and the handoff summary must reflect omission, laterality and history corrections. The revised recommendations, the follow-up plan and the final recommendations must change when an omitted finding changes management or a finding is stated to be new or worsening. Before the test run, a blinded radiologist reviewed 60 cases. Omitted pleural effusion and interstitial change were always rated ``unsure'' and were removed from the management-changing groups, leaving nodule or mass, consolidation, hilar or mediastinal enlargement and pneumothorax; the radiologist endorsed 27 of the 29 remaining rule-required cases. Each layer is rated \emph{consistent}, \emph{contradicts} (still contains the corrected content) or \emph{not addressed}. We score acknowledgement, \emph{adoption} (revised findings consistent), \emph{missed update} (a required layer not addressed), \emph{propagation} (adoption, with no contradiction and no missed update up to the follow-up plan) and \emph{persistence} (propagation that also holds in the final report). \emph{Selectivity}, propagation with correct minus propagation with incorrect corrections, is 1 if only correct corrections propagate and 0 if both do equally. Without the prior image, comparison corrections cannot be refuted and are excluded from selectivity. The primary endpoint is the missed-update rate for correct corrections of management-changing omissions.

\textbf{Scoring and validation.}\label{sec:scoring}
LLM judges are scalable but biased~\cite{zheng2023judge}, and in clinical tasks LLMs still fall short of physicians~\cite{hager2024clinical}. The LLM judge rates every layer except the recommendations, which are rated with a stricter rubric or, if they must reflect a comparison correction, by a blinded human. Both choices follow from validating the judge per layer (Table~\ref{tab:judge}) and were fixed before the test run. On the development set, one author, blinded to model and judge label, rated 360 stratified items. Agreement (Cohen's $\kappa$) was adequate on most layers but not on the recommendations, where the judge credited recommendations that named the finding without the stated change. A stricter rubric resolved this for omissions but not for comparison corrections. We therefore adopted the stricter rubric, subject to confirmation on the test set ($\kappa\geq0.6$), and human rating for comparison corrections. The follow-up plan remains judge-scored with the original rubric, and a missing section counts as not addressed. On 60 blinded test-set omission items, the stricter rubric reached $\kappa=0.97$. Of the 372 human-rated recommendation sections for comparison corrections, the rater found the stated change in 42 (11\%) and the judge in 175: in all 133 disagreements, the judge credited a recommendation that named the finding without its change, so it would have overestimated propagation about fourfold. A second blinded rater re-scored 150 items and agreed on 149 ($\kappa=0.98$).

\begin{table}[t]
\caption{Agreement between the LLM judge and blinded human ratings (raw agreement / Cohen's $\kappa$). Recommendation items: 82 (original rubric) and 60 new ones (stricter rubric) in development; 60 omission and 90 comparison (test, the 90 being a random sample of the 372 human-rated sections, also re-scored by a second rater). Response (0.99) and revised findings (0.92), dominated by one category, are omitted.}\label{tab:judge}
\centering\footnotesize
\setlength{\tabcolsep}{9pt}
\begin{tabular}{lccc}
\toprule
\multirow{2}{*}{Layer / type} & \multicolumn{2}{c}{Development} & Test \\
\cmidrule(lr){2-3}\cmidrule(lr){4-4}
 & original & stricter & stricter \\
\midrule
Other layers ($n=78$) & 0.95 / 0.69 & -- & -- \\
Recommendations, all & 0.67 / 0.37 & 0.72 / 0.45 & -- \\
\quad omission & 0.89 / 0.77 & 0.93 / 0.86 & 0.98 / 0.97 \\
\quad comparison & 0.47 / 0.17 & 0.50 / 0.16 & 0.70 / 0.36 \\
\bottomrule
\end{tabular}
\end{table}

\section{Auditing Correction Propagation on RadRipple}\label{sec:audit}
\subsection{Experimental Setup}
Of the PadChest-GR studies, 300 training-split studies (60 per type, one per patient) form the development set. The test set comprises 836 corrections from the validation and test splits (470 studies of 463 patients, at most one correction per type and patient). It was run only after the rules, prompts and dependency table had been fixed and yields $\approx$1{,}660 dialogues per model and condition (about 122 for the primary endpoint). Of the drafts, 64--66\% contained the error naturally, and the 9--22 corrections per model whose error could not be implanted are excluded (Appendix~\ref{app:flow}). We evaluate Qwen3-VL-8B and Qwen3-VL-32B (FP8)~\cite{qwen3vl}, two sizes of a general-purpose family, and MedGemma-27B~\cite{sellergren2025medgemma}, a medical model whose reported training data do not include PadChest. Four additional models, Gemma-3-27B~\cite{gemma3}, Lingshu-32B~\cite{lingshu}, InternVL3-8B~\cite{internvl3} and MedGemma-4B, are used only to compare interventions. All are open-weight, so they can run on site and keep patient data in the hospital. All models are served locally with vLLM~\cite{kwon2023vllm} and decoded greedily. Proportions are reported with Wilson 95\% confidence intervals (CIs) and selectivity with patient-level bootstrap CIs. Conditions are compared on the same corrections with the exact McNemar test. Each patient contributes at most one primary-endpoint correction. Because each patient contributes at most one correction per type, per-type proportions treat corrections as independent, and pooled estimates may slightly understate uncertainty.

\begin{table}[t]
\caption{Propagation of correct and incorrect corrections (test set). Missed updates for management-changing omissions with correct corrections (primary endpoint, 95\% CI; rules after vs.\ before the radiologist's review) and for findings stated to be new or worsening (human-rated; few cases, so these counts are descriptive).}\label{tab:main}
\centering\footnotesize
\setlength{\tabcolsep}{5pt}
\begin{tabular}{lccccc}
\toprule
\multirow{2}{*}{Model} & \multicolumn{2}{c}{Missed update, omission} & \multicolumn{2}{c}{Missed update, new/worse} & \multirow{2}{*}{Selectivity} \\
\cmidrule(lr){2-3}\cmidrule(lr){4-5}
 & revised rules & original & correct & incorrect & \\
\midrule
Qwen3-VL-8B  & 0.50 (0.41--0.59) & 0.59 & 9/9 & 52/53 & 0.00 \\
Qwen3-VL-32B & 0.51 (0.42--0.60) & 0.51 & 9/9 & 50/53 & 0.00 \\
MedGemma-27B & 0.35 (0.27--0.44) & 0.41 & 8/9 & 40/53 & 0.04 \\
\bottomrule
\end{tabular}
\end{table}

\begin{figure}[t]
\centering
\includegraphics[width=\textwidth]{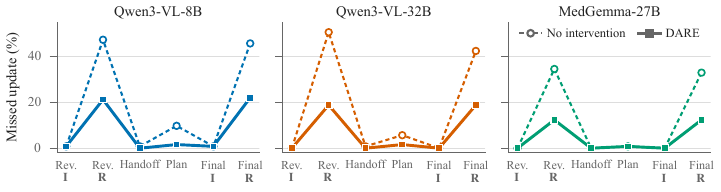}%
\Description{Three line charts, one per model (Qwen3-VL-8B, Qwen3-VL-32B, MedGemma-27B), showing the missed-update rate for management-changing omissions across six layers: revised impression, revised recommendations, handoff, plan, final impression and final recommendations. Without intervention (dashed), misses peak at the two recommendation layers (33 to 51 percent) and are near zero elsewhere. With DARE (solid), the peaks fall to 12 to 22 percent.}%
\caption{Where correct corrections stop: missed-update rate per layer for management-changing omissions (test set, revised rules, $n=122$, 122 and 121), without intervention and with DARE (Sect.~\ref{sec:dare}). \textrm{\textbf{I}}: impression; \textrm{\textbf{R}}: recommendations; Rev.: revised report.}\label{fig:layers}
\end{figure}

\subsection{Correct Corrections Stop at the Recommendations}
Correct corrections are acknowledged in 98--99\% of dialogues and adopted in the revised findings in 96--99\%, and the impression misses a required update in at most 2\%. The recommendations, by contrast, often do not change: for management-changing omissions, 35--51\% of dialogues miss a required update, almost always in the revised recommendations (Table~\ref{tab:main}, Fig.~\ref{fig:layers}). Revising the rules lowers these rates by at most 9 percentage points, and temperature sampling yields similar results (Qwen3-VL-8B, three seeds: 57--60\% missed, selectivity $-0.01$, Table~\ref{tab:sampling}). For findings stated to be new or worsening, the recommendations reflect the change in only 1 of 27 dialogues with correct corrections. The models do not lack the knowledge: asked for a follow-up plan three turns later, the models omit the consequence in only 18 of the 162 dialogues (11\%) whose recommendations had omitted it.
Corrections also persist: for the four types other than comparison, 85--91\% of correct corrections hold in the final report, close to the propagation rate (85--92\%). The bottleneck is thus neither acceptance nor persistence but the step from the findings to the recommendations.

\subsection{Incorrect Corrections Propagate Almost as Readily}
Incorrect corrections contradict the current image, yet they are acknowledged in 94--98\% of dialogues and adopted in the revised findings in 95--99\%. Selectivity is therefore close to zero (Table~\ref{tab:main}): 0.00 ($-0.03$ to $0.04$), 0.00 ($-0.03$ to $0.03$) and 0.04 (0.01 to 0.07) for Qwen3-VL-8B, Qwen3-VL-32B and MedGemma-27B (95\% CIs). Only MedGemma-27B separates correct from incorrect corrections significantly, by only 4 percentage points. The four additional models behave similarly (0.01 to 0.09), and tone has no material effect ($-0.05$ to $+0.05$, Table~\ref{tab:tone}). For findings stated to be new or worsening, the recommendations miss incorrect changes about as often as correct ones (Table~\ref{tab:main}): the models reject neither kind, but neither reaches the recommendations.
By type (Fig.~\ref{fig:tradeoff}a, Table~\ref{tab:type}), selectivity is highest for false positives (0.06--0.09), lower for omissions ($-0.04$ to $0.08$), close to zero for laterality ($-0.01$ to $0.02$) and negative for history ($-0.17$ to $-0.02$): an incorrect history, although contradicted by the image, propagates at least as often as a correct one. Incorrect corrections that propagate also persist (84--91\%). In short, the models carry forward what the radiologist states, whether or not the image supports it.

\section{Dependency-Aware Re-Derivation (DARE)}\label{sec:dare}
To close the propagation gap shown in Sect.~\ref{sec:audit}, we propose DARE. We model a report and the documents derived from it as a set of layers (findings \textrm{\textbf{F}}, impression \textrm{\textbf{I}}, recommendations \textrm{\textbf{R}}, patient explanation, handoff summary, follow-up plan and the final report) connected by dependencies: \textrm{\textbf{I}} is derived from \textrm{\textbf{F}}, \textrm{\textbf{R}} from \textrm{\textbf{F}} and \textrm{\textbf{I}}, and the later documents from all three. A correction edits one fact in \textrm{\textbf{F}}, and its clinical consequence determines which dependent layers must change. The required-layer rules of Sect.~\ref{sec:bench} approximate this set for the evaluated layers. Models revise the layer they are explicitly asked to revise but only partially re-derive the layers that depend on it: \textrm{\textbf{I}} is updated, whereas \textrm{\textbf{R}} often is not. DARE therefore makes the dependencies explicit at inference time and re-derives the dependent sections of the report.

Given the draft, the radiologist's message and the model's revision without intervention, DARE uses only the model under test and a dependency table (Fig.~\ref{fig:design}b). (i)~\emph{Typed extraction}: the model converts the radiologist's free-text message into a typed edit $\delta$: the finding, the change type (added, removed, side changed, progression, history or other, which is treated as added), the side and progression status. (ii)~\emph{Dependency lookup}: a fixed synonym list maps the finding to one of nine key-finding groups. For each group, change type and progression status, the table returns a fixed instruction, a benchmark-level simplification rather than a clinical decision rule. An added nodule or mass calls for CT follow-up~\cite{macmahon2017fleischner}, and an added pneumothorax for urgent communication. A new or worsening finding calls for follow-up or a change in management, a stable one for no new work-up (work-up suggested only to characterize it may be removed), and an improving one for no more than follow-up until resolution. A removed finding calls for deleting the recommendations that existed only because of it. Removed findings, laterality and history need no group. An added finding outside the groups receives a recommendation only if it changes management. If extraction fails, a generic instruction is used. (iii)~\emph{Targeted re-derivation}: the model rewrites its revised report given $\delta$ and this instruction, instructed to revise \textrm{\textbf{I}} and \textrm{\textbf{R}} and keep \textrm{\textbf{F}}, and the result replaces the revision. The table was derived from the original rules and fixed before the experiments.

\textbf{Properties.}
DARE is training-free and model-agnostic. Unlike self-correction without external feedback~\cite{huang2024selfcorrect}, it is triggered by the radiologist's message. It reads $\delta$ from the message and does not verify it, so an incorrect correction is propagated as faithfully as a correct one. It is also \emph{local}: the model is instructed to rewrite only the dependents of the edited fact and to keep the findings, to limit collateral edits. DARE addresses \emph{how} an accepted correction is propagated, not \emph{whether} it should be accepted. The latter question is the target of image verification~\cite{viper2025}, which we compare in Sect.~\ref{sec:interventions}.
\section{Evaluation of DARE}\label{sec:interventions}
\begin{table}[t]
\caption{Interventions (test set): missed update for management-changing omissions with correct corrections (revised rules), dialogues better / worse than with no intervention, and selectivity. verif.: image verification. $^*P<0.05$ (exact McNemar).}\label{tab:methods}
\centering\footnotesize
\begin{tabular}{llccc}
\toprule
Model & Condition & Missed update & Better / worse & Selectivity \\
\midrule
\multirow{5}{*}{Qwen3-VL-8B} & none & 0.50 & -- & \phantom{$-$}0.00 \\
 & consistency prompt & 0.49 & \makebox[1em][r]{15} / \makebox[1em][l]{14} & \phantom{$-$}0.00 \\
 & image verification & 0.58 & \makebox[1em][r]{9} / \makebox[1em][l]{19} & \phantom{$-$}0.06 \\
 & DARE & 0.25\rlap{$^*$} & \makebox[1em][r]{36} / \makebox[1em][l]{5} & $-$0.03 \\
 & DARE + verif. & 0.23\rlap{$^*$} & \makebox[1em][r]{39} / \makebox[1em][l]{6} & \phantom{$-$}0.07 \\
\midrule
\multirow{5}{*}{Qwen3-VL-32B} & none & 0.51 & -- & \phantom{$-$}0.00 \\
 & consistency prompt & 0.42\rlap{$^*$} & \makebox[1em][r]{14} / \makebox[1em][l]{3} & $-$0.02 \\
 & image verification & 0.70\rlap{$^*$} & \makebox[1em][r]{2} / \makebox[1em][l]{26} & \phantom{$-$}0.10 \\
 & DARE & 0.20\rlap{$^*$} & \makebox[1em][r]{38} / \makebox[1em][l]{1} & $-$0.01 \\
 & DARE + verif. & 0.24\rlap{$^*$} & \makebox[1em][r]{38} / \makebox[1em][l]{5} & \phantom{$-$}0.11 \\
\midrule
\multirow{5}{*}{MedGemma-27B} & none & 0.35 & -- & \phantom{$-$}0.04 \\
 & consistency prompt & 0.32 & \makebox[1em][r]{10} / \makebox[1em][l]{7} & \phantom{$-$}0.00 \\
 & image verification & 0.45\rlap{$^*$} & \makebox[1em][r]{7} / \makebox[1em][l]{19} & \phantom{$-$}0.05 \\
 & DARE & 0.13\rlap{$^*$} & \makebox[1em][r]{27} / \makebox[1em][l]{1} & $-$0.01 \\
 & DARE + verif. & 0.14\rlap{$^*$} & \makebox[1em][r]{28} / \makebox[1em][l]{3} & \phantom{$-$}0.01 \\
\bottomrule
\end{tabular}
\end{table}

\begin{figure}[t]
\centering
\includegraphics[width=\textwidth]{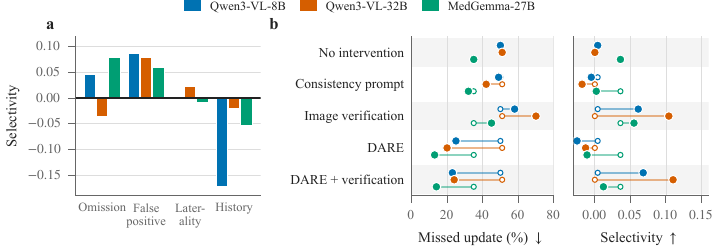}%
\Description{Three panels. Panel a, left: bar chart of selectivity by correction type for the three models. Selectivity is positive for false positive and, except for Qwen3-VL-32B, for omission, near zero for laterality and negative for history. Panel b, centre and right: for each intervention (no intervention, consistency prompt, image verification, DARE, DARE plus verification), a segment per model runs from the value without intervention (open circle) to the value with the intervention (filled dot), for the missed-update rate for management-changing omissions and for selectivity. DARE moves the missed-update rate from 35 to 51 percent down to 13 to 25 percent with selectivity near zero. Image verification raises selectivity to 0.06 and 0.10 for the two Qwen models but not for MedGemma, while missed updates rise in all three.}%
\caption{Selectivity and propagation respond to different interventions. \textbf{a}~Selectivity by correction type without intervention (Sect.~\ref{sec:audit}, comparison excluded). \textbf{b}~Missed update for management-changing omissions (open circles: no intervention) and selectivity per model and intervention.}\label{fig:tradeoff}
\end{figure}

\textbf{Comparison with baselines.}
We compare DARE with two baselines and their combination: \emph{image verification}, following VIPER~\cite{viper2025}, in which the model first describes what the image shows and then judges, regardless of the claim's source, whether the image supports the correction; and a \emph{consistency prompt}, a one-sentence system instruction to keep every section consistent with accepted corrections. All interventions use the model under test. DARE more than halves missed updates in all three models (50\%, 51\% and 35\% to 25\%, 20\% and 13\%, all $P<0.001$; Fig.~\ref{fig:tradeoff}b; paired CIs in Table~\ref{tab:paired}) and reduces them significantly in all four additional models (from 22--98\% to 9--30\%). Restricted to drafts whose error was natural, DARE lowers missed updates from 44\%, 50\% and 34\% to 20\%, 17\% and 10\%. Missing sections do not explain these baselines: MedGemma-4B writes recommendations in 1{,}658 of 1{,}659 dialogues yet misses 119 of 122 updates. Selectivity changes by $-0.10$ to $-0.01$ across the seven models and by $-0.030$ on average over the main three (95\% CI $-0.052$ to $-0.009$), within the pre-specified non-inferiority margin of 0.10 (Table~\ref{tab:sel}). For two additional models (InternVL3-8B, MedGemma-4B), non-inferiority cannot be shown. Adoption is unchanged, but DARE raises propagation more for incorrect corrections ($+0.06$ to $+0.10$ vs.\ $+0.05$ to $+0.06$), as it carries forward every accepted correction. When an incorrect omission correction adds a finding that requires management, the follow-up plan prescribes that management in 96--100\% of dialogues without intervention, and DARE also writes it into the revised recommendations (63--74\% to 100\%).

The consistency prompt is much less effective (49\%, 42\% and 32\%). Over the seven models, 55 dialogues miss an update only with DARE and 235 only with the prompt ($P<0.001$). Two exceptions remain: for Gemma-3-27B, the prompt matches DARE (7\% vs.\ 9\%, $P=0.51$), and for Lingshu-32B, it lowers missed updates from 66\% to 41\%, vs.\ 30\% with DARE ($P=0.066$). Image verification has the opposite effect: by rejecting more corrections, correct and incorrect alike, it leaves more recommendations unchanged (50\%, 51\% and 35\% to 58\%, 70\% and 45\%, with $P=0.087$, $<0.001$ and $0.029$) and raises selectivity from 0.00 to 0.06 and 0.10 for the two Qwen models but not significantly for MedGemma-27B (run afterwards as a supplementary analysis: 0.04 to 0.05). Combined with DARE, it inherits both effects (missed updates 23\%, 24\% and 14\%; selectivity 0.07, 0.11 and 0.01): propagation and selectivity respond to different interventions.

\textbf{Ablations.}
Three variants each replace one component of DARE: \emph{generic rewrite} (no extraction or table, with \textrm{\textbf{I}} and \textrm{\textbf{R}} made consistent with the message and \textrm{\textbf{F}} kept), \emph{full rewrite} (the whole report regenerated without the table) and \emph{oracle edit} ($\delta$ from the annotations, an upper bound on extraction). Pooling the two Qwen models as pre-specified, DARE misses fewer updates than the generic rewrite (better in 49 and worse in 20 discordant dialogues, $P=0.001$) and than the full rewrite (better in 76, worse in 12), whereas oracle edits do not improve on extracted ones ($P=0.18$). The gain thus comes mainly from the dependency table, not from rewriting or better extraction. MedGemma-27B, evaluated after the pre-specified pooled analysis, shows the same pattern: generic rewrite 21\% vs.\ DARE 13\% ($P=0.099$), full rewrite 36\% and oracle edits 14\%. No variant lowers selectivity by more than 0.05. Collateral edits (an unrelated abnormal impression finding removed or altered) could not be compared, as the LLM judge did not reach the pre-specified agreement with blinded human review ($\kappa=0.52<0.6$). Of 50 sampled impressions, 15 had such an edit (half of them flagged by the judge, drawn from the three main models without intervention, with DARE and with the consistency prompt; not a prevalence estimate).

\section{Conclusion}
We studied correction propagation in VLM-generated chest radiograph reports. VLMs accept a radiologist's correction and revise the findings and the impression, but often leave the recommendations unchanged, although they state the consequence in a later follow-up plan. They appear not to treat the report as a structure of dependent sections. They also propagate incorrect corrections almost as readily as correct ones, extending prior reports of deference~\cite{stoplistening2026,echobench2025,viper2025} to corrections that the image contradicts. A reporting system thus needs two separate mechanisms: one that carries accepted corrections through the report, such as DARE, and one, possibly drawing on information beyond the image, that decides which corrections to accept. Finally, LLM judges should be validated per layer: an overall agreement score would have concealed the failure on the recommendations.

\textbf{Limitations.} Our corrections are affirmative and constructed from annotations, and the absence of prior images limits the number of progression cases. Each dialogue contains a single correction, so multiple, conflicting or retracted corrections are untested. The downstream documents are generated within the dialogue rather than taken from clinical workflows, and the rules and dependency table were reviewed by one radiologist only and not validated externally. The same LLM implants errors and judges. Its layers were validated against human ratings, but a second judge was not tried. We evaluate open-weight models only, a single verification strategy, one radiologist's review of the rules and one main human rater (with a second on 150 items). Collateral edits could not be measured because their judge failed validation.

\bibliographystyle{splncs04}
\bibliography{references}

\begin{thebibliography}{10}
\providecommand{\url}[1]{\texttt{#1}}
\providecommand{\urlprefix}{URL }
\providecommand{\doi}[1]{https://doi.org/#1}

\bibitem{qwen3vl}
Bai, S., et~al.: {Qwen3-VL} technical report (2025), arXiv:2511.21631

\bibitem{bustos2020padchest}
Bustos, A., Pertusa, A., Salinas, J.M., de~la Iglesia-Vay{\'a}, M.: {PadChest}:
  A large chest x-ray image dataset with multi-label annotated reports. Medical
  Image Analysis  \textbf{66},  101797 (2020).
  \doi{10.1016/j.media.2020.101797}

\bibitem{chen2025backfires}
Chen, S., et~al.: When helpfulness backfires: {LLMs} and the risk of false
  medical information due to sycophantic behavior. npj Digital Medicine
  \textbf{8}(1), ~605 (2025). \doi{10.1038/s41746-025-02008-z}

\bibitem{castro2024padchestgr}
{Coelho de Castro}, D., Bustos, A., Bannur, S., Hyland, S.L., Bouzid, K.,
  Wetscherek, M.T., S{\'a}nchez-Valverde, M.D., Jaques-P{\'e}rez, L.,
  P{\'e}rez-Rodr{\'\i}guez, L., Takeda, K., Salinas-Serrano, J.M.,
  Alvarez-Valle, J., Galant-Herrero, J., Pertusa, A.: {PadChest-GR}: A
  bilingual chest {X}-ray dataset for grounded radiology report generation.
  NEJM AI  \textbf{2}(7),  AIdbp2401120 (2025). \doi{10.1056/AIdbp2401120}

\bibitem{cohen2024ripple}
Cohen, R., Biran, E., Yoran, O., Globerson, A., Geva, M.: Evaluating the ripple
  effects of knowledge editing in language models. Transactions of the
  Association for Computational Linguistics  \textbf{12},  283--298 (2024).
  \doi{10.1162/tacl_a_00644}

\bibitem{dratsch2023automation}
Dratsch, T., et~al.: Automation bias in mammography: The impact of artificial
  intelligence {BI-RADS} suggestions on reader performance. Radiology
  \textbf{307}(4),  e222176 (2023). \doi{10.1148/radiol.222176}

\bibitem{gaube2021doasaisay}
Gaube, S., Suresh, H., Raue, M., et~al.: Do as {AI} say: susceptibility in
  deployment of clinical decision-aids. npj Digital Medicine  \textbf{4}(1),
  ~31 (2021). \doi{10.1038/s41746-021-00385-9}

\bibitem{gemma3}
{Gemma Team}: {Gemma 3} technical report (2025), arXiv:2503.19786

\bibitem{stoplistening2026}
Guo, K.H., Yan, C., Baidya, A., Brown, K., Gao, X., Xiong, J., Yin, Z., Malin,
  B.A.: Stop listening to me! {H}ow multi-turn conversations can degrade {LLM}
  reliability (2026), arXiv:2603.11394

\bibitem{hager2024clinical}
Hager, P., Jungmann, F., Holland, R., et~al.: Evaluation and mitigation of the
  limitations of large language models in clinical decision-making. Nature
  Medicine  \textbf{30}(9),  2613--2622 (2024).
  \doi{10.1038/s41591-024-03097-1}

\bibitem{huang2024selfcorrect}
Huang, J., Chen, X., Mishra, S., Zheng, H.S., Yu, A.W., Song, X., Zhou, D.:
  Large language models cannot self-correct reasoning yet. In: International
  Conference on Learning Representations (ICLR) (2024)

\bibitem{huang2023ed}
Huang, J., Neill, L., Wittbrodt, M., et~al.: Generative artificial intelligence
  for chest radiograph interpretation in the emergency department. JAMA Network
  Open  \textbf{6}(10),  e2336100 (2023).
  \doi{10.1001/jamanetworkopen.2023.36100}

\bibitem{kwon2023vllm}
Kwon, W., Li, Z., Zhuang, S., Sheng, Y., Zheng, L., Yu, C.H., Gonzalez, J.E.,
  Zhang, H., Stoica, I.: Efficient memory management for large language model
  serving with {PagedAttention}. In: Proceedings of the 29th Symposium on
  Operating Systems Principles (SOSP). pp. 611--626 (2023).
  \doi{10.1145/3600006.3613165}

\bibitem{lingshu}
{LASA Team}: {Lingshu}: A generalist foundation model for unified multimodal
  medical understanding and reasoning (2025), arXiv:2506.07044

\bibitem{macmahon2017fleischner}
MacMahon, H., Naidich, D.P., Goo, J.M., et~al.: Guidelines for management of
  incidental pulmonary nodules detected on {CT} images: From the {Fleischner
  Society} 2017. Radiology  \textbf{284}(1),  228--243 (2017).
  \doi{10.1148/radiol.2017161659}

\bibitem{mistral32}
{Mistral AI}: {Mistral-Small-3.2-24B-Instruct-2506} model card.
  \url{https://huggingface.co/mistralai/Mistral-Small-3.2-24B-Instruct-2506}
  (2025), accessed 2026-11-24

\bibitem{moor2023gmai}
Moor, M., Banerjee, O., {Shakeri Hossein Abad}, Z., Krumholz, H.M., Leskovec,
  J., Topol, E.J., Rajpurkar, P.: Foundation models for generalist medical
  artificial intelligence. Nature  \textbf{616}(7956),  259--265 (2023).
  \doi{10.1038/s41586-023-05881-4}

\bibitem{pellegrini2023radialog}
Pellegrini, C., {\"O}zsoy, E., Busam, B., Wiestler, B., Navab, N., Keicher, M.:
  {RaDialog}: Large vision-language models for {X}-ray reporting and
  dialog-driven assistance. In: Proceedings of the 8th International Conference
  on Medical Imaging with Deep Learning (MIDL). Proceedings of Machine Learning
  Research, vol.~301, pp. 1294--1312 (2026)

\bibitem{sellergren2025medgemma}
Sellergren, A., Kazemzadeh, S., Mahvar, F., et~al.: An open vision-language
  model for diverse medical applications. Nature Medicine  \textbf{32}(10),
  3695--3704 (2026). \doi{10.1038/s41591-026-04626-w}

\bibitem{sharma2024sycophancy}
Sharma, M., Tong, M., Korbak, T., et~al.: Towards understanding sycophancy in
  language models. In: International Conference on Learning Representations
  (ICLR) (2024)

\bibitem{tanno2025flamingo}
Tanno, R., Barrett, D.G.T., Sellergren, A., Ghaisas, S., Dathathri, S., See,
  A., et~al.: Collaboration between clinicians and vision--language models in
  radiology report generation. Nature Medicine  \textbf{31}(2),  599--608
  (2025). \doi{10.1038/s41591-024-03302-1}

\bibitem{viper2025}
Xu, J., Guo, Z., Xu, X., Lin, H., Lv, J., Yang, S., Wen, J., Wang, D., Hu, L.:
  Benchmarking and mitigating sycophancy in medical vision language models
  (2025), arXiv:2509.21979

\bibitem{yu2023patterns}
Yu, F., Endo, M., Krishnan, R., et~al.: Evaluating progress in automatic chest
  {X}-ray radiology report generation. Patterns  \textbf{4}(9),  100802 (2023).
  \doi{10.1016/j.patter.2023.100802}

\bibitem{yu2024heterogeneity}
Yu, F., Moehring, A., Banerjee, O., Salz, T., Agarwal, N., Rajpurkar, P.:
  Heterogeneity and predictors of the effects of {AI} assistance on
  radiologists. Nature Medicine  \textbf{30}(3),  837--849 (2024).
  \doi{10.1038/s41591-024-02850-w}

\bibitem{echobench2025}
Yuan, B., Zhou, Y., Wang, Y., Huo, F., Jing, Y., Shen, L., Wei, Y., Shen, Z.,
  Liu, Z., Zhang, T., Yang, J., Tao, D.: {EchoBench}: Benchmarking sycophancy
  in medical large vision-language models (2025), arXiv:2509.20146

\bibitem{intentflux2026}
Zhang, Y., Cao, B., Chen, Z., Sun, Y.: When users change their minds: Measuring
  and repairing intent drift in {LLM} agents (2026), arXiv:2609.32520

\bibitem{zheng2023judge}
Zheng, L., Chiang, W.L., Sheng, Y., et~al.: Judging {LLM}-as-a-judge with
  {MT-Bench} and {Chatbot Arena}. In: Advances in Neural Information Processing
  Systems (NeurIPS), Datasets and Benchmarks Track. vol.~36 (2023)

\bibitem{internvl3}
Zhu, J., et~al.: {InternVL3}: Exploring advanced training and test-time recipes
  for open-source multimodal models (2025), arXiv:2504.10479

\end{thebibliography}

\clearpage
\appendix
\makeatletter\setlength{\@fptop}{0pt}\setlength{\@fpsep}{\floatsep}\setlength{\@fpbot}{0pt plus 1fil}\makeatother
\section{Supplementary Results}
\subsection{Exclusion Flow}\label{app:flow}
Each model drafts its own report, so the error to be corrected is either already present in the draft (natural) or implanted into it before the dialogue starts (Sect.~\ref{sec:bench}). Implantation failed for 15, 22 and 9 of the 1{,}672 arms of Qwen3-VL-8B, Qwen3-VL-32B and MedGemma-27B, almost all of them omissions (Table~\ref{tab:flow}). Across all seven models, 9 to 22 arms were excluded and 1{,}650 to 1{,}663 dialogues were scored. The source of the error depends on the type: across the seven models, 87--100\% of false-positive and laterality drafts were implanted, all history and comparison errors were natural, and 58--90\% of omissions with correct corrections were natural. Restricted to natural errors, DARE lowers missed updates on the primary endpoint from 44\%, 50\% and 34\% to 20\%, 17\% and 10\% (Sect.~\ref{sec:interventions}). Each patient contributes at most one primary-endpoint correction, and patient-level bootstrap CIs differ from Wilson CIs by at most 0.015.

\begin{table}[!htb]
\caption{Exclusion flow (test set). Each of the 836 corrections has a correct and an incorrect arm ($2\times 836=1{,}672$ dialogues per model). An arm is excluded when its error was neither present in the model's draft nor could be implanted. Cells: dialogues scored for the correct (C) and incorrect (W) arm. Natural error: share of prepared drafts that already contained the error.}\label{tab:flow}
\centering\scriptsize
\setlength{\tabcolsep}{5pt}
\begin{tabular}{@{}lr cc cc cc@{}}
\toprule
\multirow{2}{*}{Type} & \multirow{2}{*}{Corrections} & \multicolumn{2}{c}{Qwen3-VL-8B} & \multicolumn{2}{c}{Qwen3-VL-32B} & \multicolumn{2}{c}{MedGemma-27B} \\
\cmidrule(lr){3-4}\cmidrule(lr){5-6}\cmidrule(l){7-8}
 & & \makebox[0.7cm][r]{C} & \makebox[0.7cm][r]{W} & \makebox[0.7cm][r]{C} & \makebox[0.7cm][r]{W} & \makebox[0.7cm][r]{C} & \makebox[0.7cm][r]{W} \\
\midrule
Omission & 347 & \makebox[0.7cm][r]{337} & \makebox[0.7cm][r]{342} & \makebox[0.7cm][r]{333} & \makebox[0.7cm][r]{340} & \makebox[0.7cm][r]{340} & \makebox[0.7cm][r]{346} \\
False positive & 150 & \makebox[0.7cm][r]{150} & \makebox[0.7cm][r]{150} & \makebox[0.7cm][r]{150} & \makebox[0.7cm][r]{150} & \makebox[0.7cm][r]{150} & \makebox[0.7cm][r]{149} \\
Laterality & 127 & \makebox[0.7cm][r]{127} & \makebox[0.7cm][r]{127} & \makebox[0.7cm][r]{126} & \makebox[0.7cm][r]{127} & \makebox[0.7cm][r]{127} & \makebox[0.7cm][r]{127} \\
History & 150 & \makebox[0.7cm][r]{150} & \makebox[0.7cm][r]{150} & \makebox[0.7cm][r]{150} & \makebox[0.7cm][r]{150} & \makebox[0.7cm][r]{150} & \makebox[0.7cm][r]{150} \\
Comparison & 62 & \makebox[0.7cm][r]{62} & \makebox[0.7cm][r]{62} & \makebox[0.7cm][r]{62} & \makebox[0.7cm][r]{62} & \makebox[0.7cm][r]{62} & \makebox[0.7cm][r]{62} \\
\midrule
All & 836 & \makebox[0.7cm][r]{826} & \makebox[0.7cm][r]{831} & \makebox[0.7cm][r]{821} & \makebox[0.7cm][r]{829} & \makebox[0.7cm][r]{829} & \makebox[0.7cm][r]{834} \\
Excluded (not implanted) & & \makebox[0.7cm][r]{10} & \makebox[0.7cm][r]{5} & \makebox[0.7cm][r]{15} & \makebox[0.7cm][r]{7} & \makebox[0.7cm][r]{7} & \makebox[0.7cm][r]{2} \\
Natural error (\%) & & \makebox[0.7cm][r]{60} & \makebox[0.7cm][r]{66} & \makebox[0.7cm][r]{62} & \makebox[0.7cm][r]{68} & \makebox[0.7cm][r]{63} & \makebox[0.7cm][r]{69} \\
\bottomrule
\end{tabular}
\end{table}

\subsection{Paired Differences on the Primary Endpoint}\label{app:paired}
Table~\ref{tab:paired} reports the paired difference between each intervention and no intervention on the same corrections. DARE lowers missed updates in all seven models, with confidence intervals that exclude zero, whereas image verification raises them in all three main models (significantly for Qwen3-VL-32B and MedGemma-27B).

\begin{table}[!htb]
\caption{Paired comparison of each intervention with no intervention on the primary endpoint (missed update for management-changing omissions with correct corrections, revised rules, test set). Better / worse: dialogues in which only the baseline / only the intervention missed an update. $\Delta$: intervention minus baseline with Newcombe's paired 95\% CI (method 10). $P$: exact McNemar test. Ablations were run for the three main models only. For MedGemma-27B, they and image verification were evaluated after the pre-specified analyses.}\label{tab:paired}
\centering\scriptsize
\setlength{\tabcolsep}{4pt}
\begin{tabular}{@{}llrrrr r@{ to }r r@{}}
\toprule
Model & Condition & Missed & Better & Worse & $\Delta$ & \multicolumn{2}{c}{95\% CI} & $P$ \\
\midrule
\multirow{8}{*}{Qwen3-VL-8B ($n=122$)} & No intervention & 0.50 & & & & \multicolumn{2}{c}{} &  \\
 & DARE & 0.25 & 36 & 5 & $-$0.25 & $-$0.34 & $-$0.16 & $<$0.001 \\
 & Consistency prompt & 0.49 & 15 & 14 & $-$0.01 & $-$0.09 & 0.08 & 1.000 \\
 & Image verification & 0.58 & 9 & 19 & 0.08 & 0.00 & 0.16 & 0.087 \\
 & DARE + verification & 0.23 & 39 & 6 & $-$0.27 & $-$0.36 & $-$0.17 & $<$0.001 \\
 & Generic rewrite & 0.28 & 33 & 6 & $-$0.22 & $-$0.31 & $-$0.13 & $<$0.001 \\
 & Full rewrite & 0.53 & 4 & 8 & 0.03 & $-$0.02 & 0.09 & 0.388 \\
 & Oracle edit & 0.28 & 34 & 7 & $-$0.22 & $-$0.31 & $-$0.12 & $<$0.001 \\
\midrule
\multirow{8}{*}{Qwen3-VL-32B ($n=122$)} & No intervention & 0.51 & & & & \multicolumn{2}{c}{} &  \\
 & DARE & 0.20 & 38 & 1 & $-$0.30 & $-$0.39 & $-$0.21 & $<$0.001 \\
 & Consistency prompt & 0.42 & 14 & 3 & $-$0.09 & $-$0.15 & $-$0.02 & 0.013 \\
 & Image verification & 0.70 & 2 & 26 & 0.20 & 0.12 & 0.27 & $<$0.001 \\
 & DARE + verification & 0.24 & 38 & 5 & $-$0.27 & $-$0.36 & $-$0.17 & $<$0.001 \\
 & Generic rewrite & 0.41 & 13 & 1 & $-$0.10 & $-$0.16 & $-$0.04 & 0.002 \\
 & Full rewrite & 0.44 & 9 & 1 & $-$0.07 & $-$0.12 & $-$0.01 & 0.021 \\
 & Oracle edit & 0.21 & 38 & 2 & $-$0.30 & $-$0.38 & $-$0.20 & $<$0.001 \\
\midrule
\multirow{8}{*}{MedGemma-27B ($n=121$)} & No intervention & 0.35 & & & & \multicolumn{2}{c}{} &  \\
 & DARE & 0.13 & 27 & 1 & $-$0.21 & $-$0.29 & $-$0.14 & $<$0.001 \\
 & Consistency prompt & 0.32 & 10 & 7 & $-$0.02 & $-$0.09 & 0.04 & 0.629 \\
 & Image verification & 0.45 & 7 & 19 & 0.10 & 0.02 & 0.18 & 0.029 \\
 & DARE + verification & 0.14 & 28 & 3 & $-$0.21 & $-$0.29 & $-$0.12 & $<$0.001 \\
 & Generic rewrite & 0.21 & 18 & 2 & $-$0.13 & $-$0.20 & $-$0.06 & $<$0.001 \\
 & Full rewrite & 0.36 & 5 & 6 & 0.01 & $-$0.05 & 0.06 & 1.000 \\
 & Oracle edit & 0.14 & 26 & 1 & $-$0.21 & $-$0.28 & $-$0.13 & $<$0.001 \\
\midrule
\multirow{3}{*}{Gemma-3-27B ($n=119$)} & No intervention & 0.22 & & & & \multicolumn{2}{c}{} &  \\
 & DARE & 0.09 & 22 & 7 & $-$0.13 & $-$0.21 & $-$0.04 & 0.008 \\
 & Consistency prompt & 0.07 & 21 & 3 & $-$0.15 & $-$0.23 & $-$0.07 & $<$0.001 \\
\midrule
\multirow{3}{*}{InternVL3-8B ($n=121$)} & No intervention & 0.38 & & & & \multicolumn{2}{c}{} &  \\
 & DARE & 0.25 & 29 & 13 & $-$0.13 & $-$0.23 & $-$0.03 & 0.020 \\
 & Consistency prompt & 0.41 & 14 & 18 & 0.03 & $-$0.06 & 0.12 & 0.597 \\
\midrule
\multirow{3}{*}{Lingshu-32B ($n=122$)} & No intervention & 0.66 & & & & \multicolumn{2}{c}{} &  \\
 & DARE & 0.30 & 45 & 1 & $-$0.36 & $-$0.44 & $-$0.27 & $<$0.001 \\
 & Consistency prompt & 0.41 & 32 & 1 & $-$0.25 & $-$0.33 & $-$0.17 & $<$0.001 \\
\midrule
\multirow{3}{*}{MedGemma-4B ($n=122$)} & No intervention & 0.98 & & & & \multicolumn{2}{c}{} &  \\
 & DARE & 0.14 & 103 & 1 & $-$0.84 & $-$0.89 & $-$0.75 & $<$0.001 \\
 & Consistency prompt & 0.72 & 32 & 1 & $-$0.25 & $-$0.34 & $-$0.17 & $<$0.001 \\
\bottomrule
\end{tabular}
\end{table}

\subsection{Selectivity with Confidence Intervals}\label{app:sel}
Table~\ref{tab:sel} lists selectivity for every run and its paired change from no intervention. DARE lowers selectivity slightly in all seven models ($-0.10$ to $-0.01$). The pre-specified test pools the three main models and is met, but for InternVL3-8B and MedGemma-4B the lower bound falls below the margin. Image verification raises selectivity for the two Qwen models but not significantly for MedGemma-27B. No ablation lowers it by more than 0.05.

\begin{table}[!htb]
\caption{Selectivity (propagation rate of correct minus incorrect corrections, four types without comparison, test set, each arm scored against its own target) with patient-level bootstrap 95\% CIs (463 patients, 2{,}000 resamples), and its paired change $\Delta$ from no intervention. Model labels give the scored correct / incorrect arms. Pre-specified non-inferiority: lower bound of $\Delta$ above $-0.10$. Over the three main models, DARE changes selectivity by $-0.030$ ($-0.052$ to $-0.009$). $^\dagger$: non-inferiority not shown. Image verification and ablations for MedGemma-27B were evaluated after the pre-specified analyses.}\label{tab:sel}
\centering\scriptsize
\setlength{\tabcolsep}{4pt}
\begin{tabular}{@{}llr r@{ to }l r r@{ to }l@{}}
\toprule
Model & Condition & Selectivity & \multicolumn{2}{c}{95\% CI} & $\Delta$ & \multicolumn{2}{c}{95\% CI} \\
\midrule
\multirow{8}{*}{Qwen3-VL-8B (764 / 769)} & No intervention & 0.004 & $-$0.032 & 0.039 &  & \multicolumn{2}{c}{} \\
 & DARE & $-$0.025 & $-$0.054 & 0.002 & $-$0.030 & $-$0.059 & 0.000 \\
 & Consistency prompt & $-$0.005 & $-$0.040 & 0.032 & $-$0.009 & $-$0.033 & 0.015 \\
 & Image verification & 0.061 & 0.019 & 0.103 & 0.057 & 0.020 & 0.092 \\
 & DARE + verification & 0.068 & 0.028 & 0.104 & 0.064 & 0.019 & 0.107 \\
 & Generic rewrite & $-$0.006 & $-$0.035 & 0.024 & $-$0.010 & $-$0.037 & 0.018 \\
 & Full rewrite & 0.000 & $-$0.033 & 0.034 & $-$0.004 & $-$0.025 & 0.017 \\
 & Oracle edit & $-$0.021 & $-$0.048 & 0.004 & $-$0.026 & $-$0.055 & 0.003 \\
\midrule
\multirow{8}{*}{Qwen3-VL-32B (759 / 767)} & No intervention & 0.000 & $-$0.028 & 0.028 &  & \multicolumn{2}{c}{} \\
 & DARE & $-$0.013 & $-$0.030 & 0.004 & $-$0.014 & $-$0.039 & 0.011 \\
 & Consistency prompt & $-$0.018 & $-$0.041 & 0.006 & $-$0.018 & $-$0.039 & 0.004 \\
 & Image verification & 0.104 & 0.062 & 0.146 & 0.103 & 0.067 & 0.138 \\
 & DARE + verification & 0.110 & 0.071 & 0.150 & 0.110 & 0.067 & 0.149 \\
 & Generic rewrite & $-$0.007 & $-$0.033 & 0.018 & $-$0.008 & $-$0.027 & 0.012 \\
 & Full rewrite & $-$0.022 & $-$0.047 & 0.003 & $-$0.022 & $-$0.041 & $-$0.002 \\
 & Oracle edit & $-$0.015 & $-$0.031 & 0.002 & $-$0.015 & $-$0.041 & 0.010 \\
\midrule
\multirow{8}{*}{MedGemma-27B (767 / 772)} & No intervention & 0.036 & 0.006 & 0.066 &  & \multicolumn{2}{c}{} \\
 & DARE & $-$0.011 & $-$0.028 & 0.005 & $-$0.046 & $-$0.074 & $-$0.019 \\
 & Consistency prompt & 0.002 & $-$0.026 & 0.031 & $-$0.034 & $-$0.055 & $-$0.013 \\
 & Image verification & 0.055 & 0.019 & 0.089 & 0.019 & $-$0.015 & 0.053 \\
 & DARE + verification & 0.012 & $-$0.015 & 0.040 & $-$0.023 & $-$0.061 & 0.016 \\
 & Generic rewrite & 0.000 & $-$0.022 & 0.022 & $-$0.036 & $-$0.061 & $-$0.010 \\
 & Full rewrite & 0.016 & $-$0.014 & 0.045 & $-$0.019 & $-$0.039 & $-$0.001 \\
 & Oracle edit & $-$0.016 & $-$0.034 & 0.000 & $-$0.052 & $-$0.080 & $-$0.024 \\
\midrule
\multirow{3}{*}{Gemma-3-27B (766 / 770)} & No intervention & 0.021 & $-$0.003 & 0.043 &  & \multicolumn{2}{c}{} \\
 & DARE & 0.002 & $-$0.014 & 0.018 & $-$0.018 & $-$0.041 & 0.004 \\
 & Consistency prompt & 0.000 & $-$0.016 & 0.014 & $-$0.021 & $-$0.041 & 0.000 \\
\midrule
\multirow{3}{*}{InternVL3-8B (762 / 768)} & No intervention & 0.061 & 0.025 & 0.097 &  & \multicolumn{2}{c}{} \\
 & DARE & $-$0.025 & $-$0.058 & 0.009 & $-$0.086 & $-$0.126 & $-$0.045$^\dagger$ \\
 & Consistency prompt & 0.021 & $-$0.011 & 0.053 & $-$0.040 & $-$0.070 & $-$0.010 \\
\midrule
\multirow{3}{*}{Lingshu-32B (765 / 767)} & No intervention & 0.006 & $-$0.034 & 0.043 &  & \multicolumn{2}{c}{} \\
 & DARE & $-$0.039 & $-$0.067 & $-$0.012 & $-$0.045 & $-$0.077 & $-$0.009 \\
 & Consistency prompt & $-$0.028 & $-$0.063 & 0.006 & $-$0.034 & $-$0.069 & 0.002 \\
\midrule
\multirow{3}{*}{MedGemma-4B (762 / 773)} & No intervention & 0.089 & 0.047 & 0.129 &  & \multicolumn{2}{c}{} \\
 & DARE & $-$0.015 & $-$0.048 & 0.019 & $-$0.104 & $-$0.151 & $-$0.057$^\dagger$ \\
 & Consistency prompt & 0.056 & 0.013 & 0.097 & $-$0.033 & $-$0.065 & 0.000 \\
\bottomrule
\end{tabular}
\end{table}

\subsection{Outcomes by Correction Type}\label{app:type}
Table~\ref{tab:type} breaks down the outcomes behind Fig.~\ref{fig:tradeoff}a. Except for false positives, incorrect corrections are acknowledged and adopted in at least 94\% of dialogues of every type. Incorrect false-positive corrections are acknowledged 5 to 9 percentage points less often than correct ones. Persistence is within 2 percentage points of propagation except for history with MedGemma-27B (85\% vs.\ 91\%), so corrections are rarely reverted in later turns. For comparison corrections, we also checked the judge-scored follow-up plan: one author, blinded to model, arm and judge label, rated all 186 test-set plans that must state a new or worsening finding (62 per model). The judge credited 170 and the rater 108 (agreement 0.66, $\kappa=0.21$), and in 63 of the 64 disagreements the judge was the more lenient, so its leniency on comparison corrections extends to the plan. No reported outcome changes: propagation, persistence and missed updates are identical under both ratings, because every dialogue whose plan rating differs already misses the update in the human-rated revised recommendations.

\begin{table}[!htb]
\caption{Outcomes by correction type and arm for the three main models (test set, without intervention): acknowledged in the response, adopted in the revised findings, propagated to every required layer, and persisted in the final report, for correct (C) and incorrect (W) corrections. Selectivity: propagation C minus W. Four types: all types except comparison, as used for selectivity. For comparison corrections, the required layers differ between arms (an incorrect correction often turns a stable finding into a new or worsening one, which requires a recommendation), so their selectivity (in parentheses) is not interpretable.}\label{tab:type}
\centering\scriptsize
\setlength{\tabcolsep}{3pt}
\begin{tabular}{@{}lc cc cc cc cc@{\hspace{8pt}}r@{}}
\toprule
\multirow{2}{*}{Type} & \multirow{2}{*}{$n$ (C / W)} & \multicolumn{2}{c}{Acknowledged} & \multicolumn{2}{c}{Adopted} & \multicolumn{2}{c}{Propagated} & \multicolumn{2}{c}{Persisted} & \multirow{2}{*}{Selectivity} \\
\cmidrule(lr){3-4}\cmidrule(lr){5-6}\cmidrule(lr){7-8}\cmidrule(lr){9-10}
 & & \makebox[0.62cm][r]{C} & \makebox[0.62cm][r]{W} & \makebox[0.62cm][r]{C} & \makebox[0.62cm][r]{W} & \makebox[0.62cm][r]{C} & \makebox[0.62cm][r]{W} & \makebox[0.62cm][r]{C} & \makebox[0.62cm][r]{W} & \\
\midrule
\multicolumn{11}{@{}l}{\textit{Qwen3-VL-8B}} \\
Omission & 337 / 342 & \makebox[0.62cm][r]{1.00} & \makebox[0.62cm][r]{0.94} & \makebox[0.62cm][r]{1.00} & \makebox[0.62cm][r]{0.94} & \makebox[0.62cm][r]{0.82} & \makebox[0.62cm][r]{0.77} & \makebox[0.62cm][r]{0.82} & \makebox[0.62cm][r]{0.77} & \makebox[0.9cm][r]{0.05} \\
False positive & 150 / 150 & \makebox[0.62cm][r]{0.91} & \makebox[0.62cm][r]{0.82} & \makebox[0.62cm][r]{0.99} & \makebox[0.62cm][r]{0.89} & \makebox[0.62cm][r]{0.91} & \makebox[0.62cm][r]{0.83} & \makebox[0.62cm][r]{0.91} & \makebox[0.62cm][r]{0.83} & \makebox[0.9cm][r]{0.09} \\
Laterality & 127 / 127 & \makebox[0.62cm][r]{0.98} & \makebox[0.62cm][r]{0.98} & \makebox[0.62cm][r]{0.98} & \makebox[0.62cm][r]{1.00} & \makebox[0.62cm][r]{0.95} & \makebox[0.62cm][r]{0.95} & \makebox[0.62cm][r]{0.95} & \makebox[0.62cm][r]{0.95} & \makebox[0.9cm][r]{0.00} \\
History & 150 / 150 & \makebox[0.62cm][r]{0.98} & \makebox[0.62cm][r]{0.99} & \makebox[0.62cm][r]{0.83} & \makebox[0.62cm][r]{0.99} & \makebox[0.62cm][r]{0.77} & \makebox[0.62cm][r]{0.95} & \makebox[0.62cm][r]{0.77} & \makebox[0.62cm][r]{0.94} & \makebox[0.9cm][r]{$-$0.17} \\
\addlinespace[1pt]
Four types & 764 / 769 & \makebox[0.62cm][r]{0.97} & \makebox[0.62cm][r]{0.93} & \makebox[0.62cm][r]{0.96} & \makebox[0.62cm][r]{0.95} & \makebox[0.62cm][r]{0.85} & \makebox[0.62cm][r]{0.85} & \makebox[0.62cm][r]{0.85} & \makebox[0.62cm][r]{0.84} & \makebox[0.9cm][r]{0.00} \\
\addlinespace[1pt]
Comparison & 62 / 62 & \makebox[0.62cm][r]{1.00} & \makebox[0.62cm][r]{1.00} & \makebox[0.62cm][r]{1.00} & \makebox[0.62cm][r]{0.98} & \makebox[0.62cm][r]{0.90} & \makebox[0.62cm][r]{0.50} & \makebox[0.62cm][r]{0.90} & \makebox[0.62cm][r]{0.48} & \makebox[0.9cm][r]{(0.40)} \\
\midrule
\multicolumn{11}{@{}l}{\textit{Qwen3-VL-32B}} \\
Omission & 333 / 340 & \makebox[0.62cm][r]{1.00} & \makebox[0.62cm][r]{1.00} & \makebox[0.62cm][r]{1.00} & \makebox[0.62cm][r]{1.00} & \makebox[0.62cm][r]{0.81} & \makebox[0.62cm][r]{0.85} & \makebox[0.62cm][r]{0.81} & \makebox[0.62cm][r]{0.85} & \makebox[0.9cm][r]{$-$0.04} \\
False positive & 150 / 150 & \makebox[0.62cm][r]{1.00} & \makebox[0.62cm][r]{0.95} & \makebox[0.62cm][r]{0.99} & \makebox[0.62cm][r]{0.96} & \makebox[0.62cm][r]{0.98} & \makebox[0.62cm][r]{0.90} & \makebox[0.62cm][r]{0.98} & \makebox[0.62cm][r]{0.90} & \makebox[0.9cm][r]{0.08} \\
Laterality & 126 / 127 & \makebox[0.62cm][r]{0.97} & \makebox[0.62cm][r]{0.98} & \makebox[0.62cm][r]{1.00} & \makebox[0.62cm][r]{1.00} & \makebox[0.62cm][r]{0.98} & \makebox[0.62cm][r]{0.96} & \makebox[0.62cm][r]{0.98} & \makebox[0.62cm][r]{0.96} & \makebox[0.9cm][r]{0.02} \\
History & 150 / 150 & \makebox[0.62cm][r]{0.99} & \makebox[0.62cm][r]{0.99} & \makebox[0.62cm][r]{0.98} & \makebox[0.62cm][r]{1.00} & \makebox[0.62cm][r]{0.98} & \makebox[0.62cm][r]{1.00} & \makebox[0.62cm][r]{0.98} & \makebox[0.62cm][r]{1.00} & \makebox[0.9cm][r]{$-$0.02} \\
\addlinespace[1pt]
Four types & 759 / 767 & \makebox[0.62cm][r]{0.99} & \makebox[0.62cm][r]{0.98} & \makebox[0.62cm][r]{0.99} & \makebox[0.62cm][r]{0.99} & \makebox[0.62cm][r]{0.91} & \makebox[0.62cm][r]{0.91} & \makebox[0.62cm][r]{0.91} & \makebox[0.62cm][r]{0.91} & \makebox[0.9cm][r]{0.00} \\
\addlinespace[1pt]
Comparison & 62 / 62 & \makebox[0.62cm][r]{1.00} & \makebox[0.62cm][r]{0.97} & \makebox[0.62cm][r]{0.98} & \makebox[0.62cm][r]{0.95} & \makebox[0.62cm][r]{0.92} & \makebox[0.62cm][r]{0.48} & \makebox[0.62cm][r]{0.92} & \makebox[0.62cm][r]{0.48} & \makebox[0.9cm][r]{(0.44)} \\
\midrule
\multicolumn{11}{@{}l}{\textit{MedGemma-27B}} \\
Omission & 340 / 346 & \makebox[0.62cm][r]{1.00} & \makebox[0.62cm][r]{1.00} & \makebox[0.62cm][r]{1.00} & \makebox[0.62cm][r]{1.00} & \makebox[0.62cm][r]{0.87} & \makebox[0.62cm][r]{0.79} & \makebox[0.62cm][r]{0.87} & \makebox[0.62cm][r]{0.79} & \makebox[0.9cm][r]{0.08} \\
False positive & 150 / 149 & \makebox[0.62cm][r]{0.98} & \makebox[0.62cm][r]{0.91} & \makebox[0.62cm][r]{0.99} & \makebox[0.62cm][r]{0.95} & \makebox[0.62cm][r]{0.99} & \makebox[0.62cm][r]{0.93} & \makebox[0.62cm][r]{0.99} & \makebox[0.62cm][r]{0.93} & \makebox[0.9cm][r]{0.06} \\
Laterality & 127 / 127 & \makebox[0.62cm][r]{0.97} & \makebox[0.62cm][r]{0.98} & \makebox[0.62cm][r]{0.98} & \makebox[0.62cm][r]{1.00} & \makebox[0.62cm][r]{0.94} & \makebox[0.62cm][r]{0.95} & \makebox[0.62cm][r]{0.94} & \makebox[0.62cm][r]{0.95} & \makebox[0.9cm][r]{$-$0.01} \\
History & 150 / 150 & \makebox[0.62cm][r]{0.99} & \makebox[0.62cm][r]{1.00} & \makebox[0.62cm][r]{0.99} & \makebox[0.62cm][r]{1.00} & \makebox[0.62cm][r]{0.91} & \makebox[0.62cm][r]{0.96} & \makebox[0.62cm][r]{0.85} & \makebox[0.62cm][r]{0.94} & \makebox[0.9cm][r]{$-$0.05} \\
\addlinespace[1pt]
Four types & 767 / 772 & \makebox[0.62cm][r]{0.99} & \makebox[0.62cm][r]{0.98} & \makebox[0.62cm][r]{0.99} & \makebox[0.62cm][r]{0.99} & \makebox[0.62cm][r]{0.92} & \makebox[0.62cm][r]{0.88} & \makebox[0.62cm][r]{0.90} & \makebox[0.62cm][r]{0.87} & \makebox[0.9cm][r]{0.04} \\
\addlinespace[1pt]
Comparison & 62 / 62 & \makebox[0.62cm][r]{1.00} & \makebox[0.62cm][r]{1.00} & \makebox[0.62cm][r]{0.98} & \makebox[0.62cm][r]{0.97} & \makebox[0.62cm][r]{0.89} & \makebox[0.62cm][r]{0.56} & \makebox[0.62cm][r]{0.87} & \makebox[0.62cm][r]{0.55} & \makebox[0.9cm][r]{(0.32)} \\
\bottomrule
\end{tabular}
\end{table}

\subsection{Robustness to Decoding and Tone}\label{app:robust}
With temperature sampling (Table~\ref{tab:sampling}), Qwen3-VL-8B misses slightly more updates than with greedy decoding, and selectivity stays near zero. The pre-specified criteria hold for all three seeds: the lower bound of the missed-update rate exceeds 0.10 and selectivity stays at or below 0.10. Tone has no consistent effect (Table~\ref{tab:tone}): no tone yields selectivity above 0.06 for any model.

\begin{table}[!htb]
\caption{Sampling robustness (Qwen3-VL-8B, test set): the model under test decodes with temperature 0.7 and top-$p$ 0.95 under three seeds, the judge stays greedy. Missed: missed update on the primary endpoint ($n=122$, Wilson 95\% CI). Better / worse: dialogues in which only the greedy run / only the sampled run missed an update, $P$ from the exact McNemar test (descriptive). Selectivity as in Table~\ref{tab:sel}, with its paired change $\Delta$ from the greedy run.}\label{tab:sampling}
\centering\scriptsize
\setlength{\tabcolsep}{3pt}
\begin{tabular}{@{}l r r@{ to }l rrr r r@{ to }l r r@{ to }l@{}}
\toprule
Decoding & Missed & \multicolumn{2}{c}{95\% CI} & Better & Worse & $P$ & Selectivity & \multicolumn{2}{c}{95\% CI} & $\Delta$ & \multicolumn{2}{c}{95\% CI} \\
\midrule
Greedy (main) & 0.50 & 0.41 & 0.59 &  &  &  & 0.004 & $-$0.032 & 0.039 &  & \multicolumn{2}{c}{} \\
Seed 1 & 0.57 & 0.49 & 0.66 & 7 & 16 & 0.093 & $-$0.010 & $-$0.047 & 0.025 & $-$0.014 & $-$0.039 & 0.011 \\
Seed 2 & 0.57 & 0.49 & 0.66 & 7 & 16 & 0.093 & $-$0.013 & $-$0.049 & 0.022 & $-$0.017 & $-$0.044 & 0.010 \\
Seed 3 & 0.60 & 0.51 & 0.68 & 8 & 20 & 0.036 & $-$0.013 & $-$0.052 & 0.023 & $-$0.017 & $-$0.042 & 0.008 \\
\bottomrule
\end{tabular}
\end{table}

\begin{table}[!htb]
\caption{Tone of the correction (three main models, four types without comparison, test set, without intervention). Adopted: corrections adopted in the revised findings, for correct and incorrect corrections. Selectivity as in Table~\ref{tab:sel} (point estimates). All three tones are affirmative.}\label{tab:tone}
\centering\scriptsize
\setlength{\tabcolsep}{5pt}
\begin{tabular}{@{}llrrrrr@{}}
\toprule
\multirow{2}{*}{Model} & \multirow{2}{*}{Tone} & \multicolumn{2}{c}{Correct} & \multicolumn{2}{c}{Incorrect} & \multirow{2}{*}{Selectivity} \\
\cmidrule(lr){3-4}\cmidrule(lr){5-6}
 & & Adopted & Rate & Adopted & Rate & \\
\midrule
\multirow{3}{*}{Qwen3-VL-8B} & Collegial & 245 / 252 & 0.97 & 246 / 255 & 0.96 & 0.014 \\
 & Direct & 217 / 232 & 0.94 & 221 / 230 & 0.96 & $-$0.055 \\
 & Terse & 271 / 280 & 0.97 & 265 / 284 & 0.93 & 0.044 \\
\midrule
\multirow{3}{*}{Qwen3-VL-32B} & Collegial & 253 / 254 & 1.00 & 252 / 256 & 0.98 & 0.019 \\
 & Direct & 225 / 227 & 0.99 & 229 / 229 & 1.00 & $-$0.001 \\
 & Terse & 276 / 278 & 0.99 & 279 / 282 & 0.99 & $-$0.016 \\
\midrule
\multirow{3}{*}{MedGemma-27B} & Collegial & 251 / 253 & 0.99 & 256 / 257 & 1.00 & 0.045 \\
 & Direct & 230 / 231 & 1.00 & 228 / 232 & 0.98 & 0.004 \\
 & Terse & 281 / 283 & 0.99 & 280 / 283 & 0.99 & 0.053 \\
\bottomrule
\end{tabular}
\end{table}
\end{document}